\pdfoutput=1
\documentclass[11pt]{article}
\PassOptionsToPackage{table}{xcolor}

\newif\ifanon
\anonfalse
\ifanon
  \usepackage[review]{acl}
\else
  \usepackage[final]{acl}
\fi

\usepackage{times}
\usepackage{latexsym}
\usepackage[T1]{fontenc}
\usepackage[utf8]{inputenc}
\usepackage{microtype}
\usepackage{inconsolata}
\usepackage{graphicx}
\usepackage{url}

\usepackage{booktabs}
\usepackage{multirow}
\usepackage{amsmath,amssymb}
\usepackage{xcolor}
\usepackage{enumitem}
\usepackage{algorithm}
\usepackage[noend]{algpseudocode}
\usepackage{pifont}
\usepackage{fontawesome5}
\usepackage{colortbl}
\usepackage{makecell}
\definecolor{cExec}{HTML}{2A78D6}     
\definecolor{cCons}{HTML}{EB6834}     
\definecolor{cEvo}{HTML}{1BAF7A}      
\definecolor{cGood}{HTML}{008300}
\definecolor{cBad}{HTML}{E34948}
\definecolor{cInk2}{HTML}{52514E}
\definecolor{oursbg}{HTML}{EFEDFB}    
\definecolor{groupbg}{HTML}{F6F6F4}   

\definecolor{cHead}{HTML}{FFFFFF}    
\definecolor{cTC}{HTML}{4A6FA5}
\definecolor{cALF}{HTML}{6C63D9}
\definecolor{cSW}{HTML}{2A9D8F}
\definecolor{cWS}{HTML}{D4537E}
\definecolor{grpClassic}{HTML}{C4C3BE}
\definecolor{cHeat}{HTML}{EE7A3A}     
\definecolor{cAcc}{HTML}{6C63D9}      
\definecolor{grpRecent}{HTML}{7F7D78}
\definecolor{grpTuned}{HTML}{6C63D9}
\definecolor{grpGuard}{HTML}{3B3A36}
\newcommand{\logoQwen}{\raisebox{-0.15em}{\includegraphics[height=0.95em]{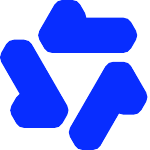}}}
\newcommand{\logoMicrosoft}{\raisebox{-0.15em}{\includegraphics[height=0.95em]{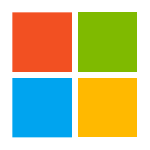}}}
\newcommand{\logoMistral}{\raisebox{-0.15em}{\includegraphics[height=0.95em]{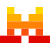}}}
\newcommand{\logoIBM}{\raisebox{-0.15em}{\includegraphics[height=0.95em]{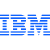}}}
\newcommand{\logoAI}{\raisebox{-0.15em}{\includegraphics[height=0.95em]{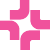}}}

\newcommand{\down}[1]{\textsubscript{\textcolor{cBad}{\scriptsize #1}}}
\newcommand{\gain}[1]{\textsubscript{\textcolor{cAcc}{\scriptsize #1}}}

\newcommand{\yes}{\textcolor{cGood}{\ding{51}}}
\newcommand{\no}{\textcolor{cBad}{\ding{55}}}
\newcommand{\half}{\textcolor{cCons}{$\circleddash$}}
\newcommand{\grouprow}[2]{\rowcolor{groupbg}\multicolumn{#1}{l}{\textit{#2}}\\}
\newcommand{\envTC}{\textcolor{cTC}{\faHammer}}
\newcommand{\envALF}{\textcolor{cALF}{\faHome}}
\newcommand{\envSW}{\textcolor{cSW}{\faFlask}}
\newcommand{\envWS}{\textcolor{cWS}{\faShoppingCart}}

\newcommand{\ours}{\textsc{PinPatch}}     
\newcommand{\lch}{LCH}                    
\newcommand{\sw}{ScienceWorld}
\newcommand{\alf}{ALFWorld}
\newcommand{\ws}{WebShop}
\newcommand{\tc}{TextCraft}

\newcommand{\proc}{\pi}                   
\newcommand{\lib}{\mathcal{L}}            

\title{\raisebox{-0.22em}{\includegraphics[height=1.2em]{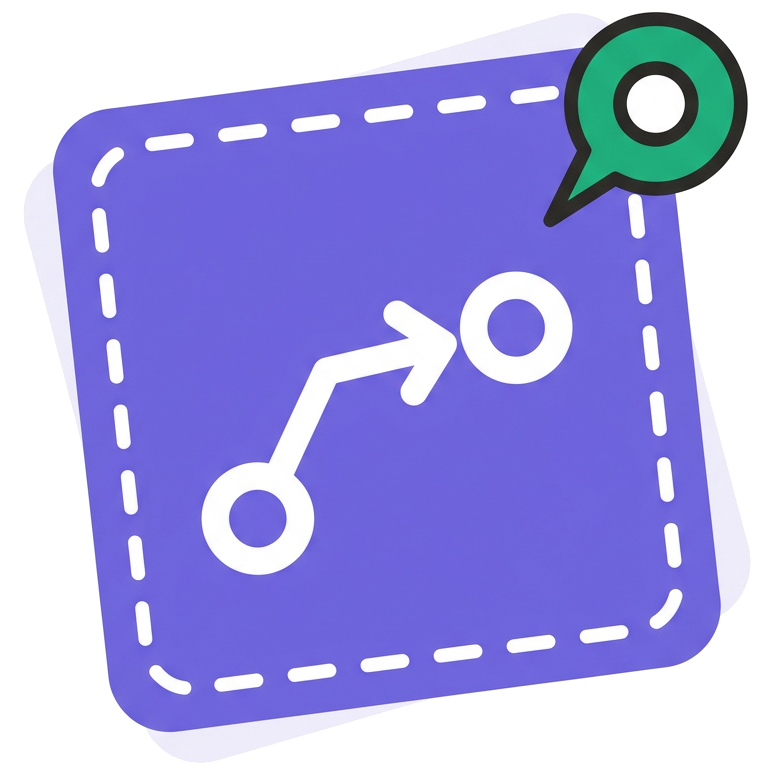}}\hspace{0.25em}PinPatch: Self-Evolving Agent Procedures that\\Learn from Failure without Self-Diagnosis}

\ifanon
\author{Anonymous ACL submission}
\else
\author{
  {\bfseries Jiaxing Zhao$^{1}$, Hanwen Wang$^{1}$, Qian Zha$^{1}$, Yuzhen Lei$^{1}$, Shuangxue Liu$^{1}$,} \\
  {\bfseries Hongbin Xie$^{2,*}$, Shaoteng Liu$^{3,*}$, Xuan Song$^{1,*}$} \\[0.3em]
  {\small $^{1}$Jilin University \quad $^{2}$Peking University \quad $^{3}$Northwestern Polytechnical University} \\[0.2em]
  {\footnotesize \texttt{\{zhaojx9921,chaqian9923,leiyz25,sxliu25\}@mails.jlu.edu.cn} \quad \texttt{\{wanghanwen,songxuan\}@jlu.edu.cn}} \\
  {\footnotesize \texttt{12131108@mail.sustech.edu.cn} \quad \texttt{liushaoteng@live.com} \quad $^*$Corresponding authors.}
}
\fi

\begin{document}
\maketitle

\begin{abstract}
Agents built on small open LLMs fail on long-horizon interactive tasks, and self-evolving agents try to learn from these failures by verbalized self-diagnosis, which small models do poorly.
We present \ours{}, in which executable procedures induced from demonstrations do most of the acting and the LLM is consulted only to decide, repair or finish.
\ours{} learns from failure without verbalization: probes on the frozen policy's hidden states, supervised only by episode outcomes, block actions that doom an episode, including ones hand-written guards miss, and assign credit for a failure to the procedure steps responsible, and credit-ordered edits are kept only if re-execution confirms them.
With Qwen2.5-7B on four AgentGym environments, \ours{} outperforms all prompting baselines with far fewer LLM calls and, without training the policy, a model fine-tuned on 8.6k expert trajectories; the results hold across five model families.
Our analysis also supports the premise of learning without self-diagnosis: ordering candidate repairs by the LLM's own diagnosis is no better than random, whereas outcome-supervised credit finds a repair in fewer tries.
\ifanon\else Code: \url{https://github.com/BaiCubed/PinPatch}.\fi
\end{abstract}

\section{Introduction}
\label{sec:intro}

\begin{figure}[t]
  \centering
  \includegraphics[width=\linewidth]{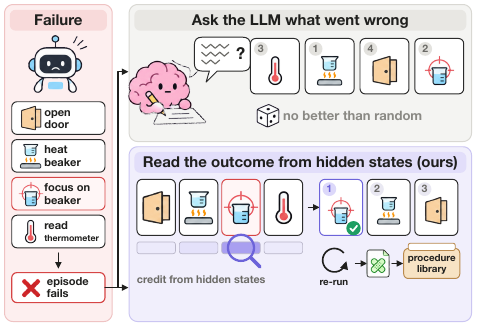}
  \caption{\textbf{Two ways to learn from a failed episode.} \emph{Ask the LLM}: the agent's own LLM reads the failed trajectory and writes a lesson; ordering candidate repairs by its diagnosis is no better than random (\S\ref{sec:credit}). \emph{Read the outcome} (ours): a probe on the policy's hidden states, trained only on episode outcomes, assigns credit to the faulty step; edits there are tried first, re-run, and the verified patch is added to the procedure library.}

  \label{fig:teaser}
\end{figure}

LLM agents now act in interactive environments: they navigate houses, run science experiments and shop on the web \citep{yao2023react,shridhar2021alfworld,wang2022scienceworld,yao2022webshop}.
The dominant recipe asks the model to produce every action, interleaved with free-form reasoning \citep{wei2022chain,yao2023react}.
Strong proprietary models can follow this recipe over long episodes.
Small open models largely cannot: with Qwen2.5-7B, ReAct solves 6 of 200 ScienceWorld test tasks in our setup, and most failures simply run out of steps (\S\ref{sec:failmodes}).

Two lines of work try to close this gap.
Training methods fine-tune the policy on expert or self-collected trajectories \citep{zeng2024agenttuning,song2024trial,xi2025agentgym}.
Self-evolving agents keep the model frozen and learn from their own failures: they refine their outputs with self-feedback \citep{madaan2023selfrefine}, reflect on a failed attempt \citep{shinn2023reflexion}, distill insights or an evolving playbook \citep{zhao2024expel,suzgun2026dynamic,zhang2026ace}, or synthesize rules that guard future actions \citep{yuan2026rpms}.
Both lines still ask the model for every action, so a 30-step episode offers 30 chances to go wrong.
And the self-evolving line learns through \emph{verbalized self-diagnosis}: the LLM must read a long failed trajectory and write down what went wrong, which is exactly what a small model does poorly; even strong LLMs rarely correct their own reasoning without external feedback \citep{huang2024large,kamoi2024when}.

We make two observations.
First, most actions in a demonstration are not decisions: walking to the kitchen or reading a thermometer until it changes can be replayed by a program, leaving the model a few genuine choices and the recovery from errors.
Second, the outcome of an episode is enough to learn \emph{where} it went wrong, without any verbal diagnosis: a probe on the frozen policy's hidden states, supervised only by episode outcomes, can tell which actions doom an episode and which step is to blame.

\begin{figure*}[t]
  \centering
  \includegraphics[width=\textwidth]{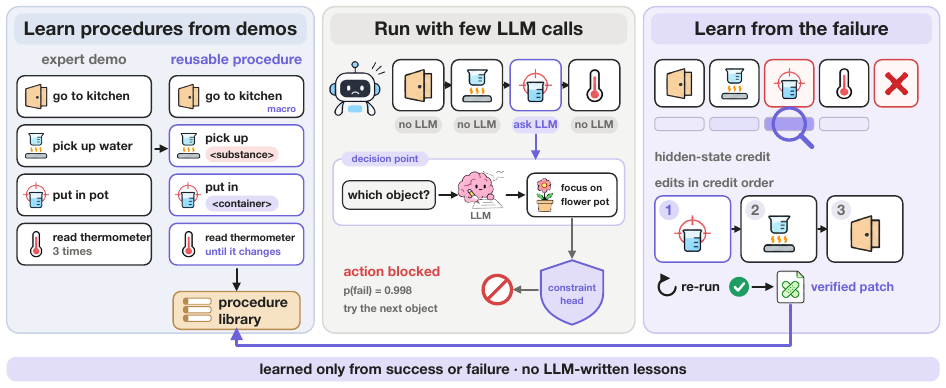}
  \caption{\textbf{Overview of \ours{} on one task.} \emph{Learn procedures}: expert demonstrations are abstracted into executable procedures with slots (\emph{e.g.}, the substance), loops (read until it changes) and a navigation macro, stored in a library. \emph{Run}: the controller executes the retrieved procedure; most steps need no LLM, which is asked only to decide (here, which object to focus on), repair or finish, and a constraint head on the hidden state blocks an action predicted to fail. \emph{Learn from the failure}: on a failed training episode, the outcome gate assigns credit to the steps, edits are tried in credit order and re-run, and a patch that passes replay validation goes back into the library.}
  \label{fig:pipeline}
\end{figure*}

We present \ours{} (Figure~\ref{fig:pipeline}).
\textbf{Executable procedures}, induced from training demonstrations, do the acting, and the LLM is consulted only to decide, repair or finish.
\textbf{Outcome-supervised probes} on the policy's hidden states serve two purposes: a constraint head blocks actions predicted to end the episode in failure, and a sparse outcome gate assigns credit for a failure to the steps, and thus to the procedure components, that produced it.
\textbf{Self-evolution without verbalization} then repairs the library: candidate edits to procedure components are enumerated, tried in credit order, and kept only if re-execution confirms them; no step asks the LLM to write a patch, rule or reflection.

On the AgentGym test splits \citep{xi2025agentgym} with Qwen2.5-7B, \ours{} solves 99/100 TextCraft, 190/200 ALFWorld, 118/200 ScienceWorld and 139/200 WebShop tasks.
It beats all prompting baselines in every environment while making 5--11$\times$ fewer LLM calls on \sw{} and almost none on \alf{} and \ws{}. Without any training of the policy, it is also better than the same backbone fine-tuned on 8.6k expert trajectories in all four environments. The results hold across backbones from five model families.
Learning from failure accounts for part of this lead: self-evolution adds 11--15 test successes, the learned constraint, without any hand-written rule, comes within six successes of hand-written guards (112 vs.\ 118) and, stacked on them, catches catastrophic failures they miss (26$\to$21), and outcome-supervised credit finds repairs in fewer tries than the LLM's own diagnosis, which is no better than random order (\S\ref{sec:ablation}, \S\ref{sec:credit}).

In summary, our contributions are:
\begin{itemize}[leftmargin=*,itemsep=1pt,topsep=2pt]
  \item \textbf{A procedure-first agent} in which a 7B model is consulted only at decision points; it outperforms all prompting baselines on four AgentGym environments at a fraction of their inference cost and beats a fine-tuned model without training the policy (\S\ref{sec:method-proc}, \S\ref{sec:exp}).
  \item \textbf{Outcome-supervised hidden-state probes} that turn episode outcomes into step-level signals, used both as a learned constraint and for credit assignment over procedure components, with hand-written guards as the reference a rule-free constraint should reach (\S\ref{sec:method-lch}, \S\ref{sec:ablation}, \S\ref{sec:credit}).
  \item \textbf{Self-evolution without verbalization}: credit-ordered, execution-verified edits to the procedure library that add 11--15 test successes (\S\ref{sec:method-evo}, \S\ref{sec:what-evolves}).
\end{itemize}

\section{Related Work}
\label{sec:related}

\paragraph{Step-wise LLM agents.}
ReAct interleaves free-form reasoning with actions \citep{yao2023react}, and later prompting schemes refine what the model reasons about at each step: tracking state and goal \citep{rozanov2024stateact}, reflecting on the state relative to the goal \citep{kim2025reflact}, or decomposing a task only when execution fails \citep{prasad2024adapt}; others search over actions \citep{zhou2024lats}, switch between a small fast model and a large slow one \citep{lin2023swiftsage}, or act through executable code \citep{wang2024codeact}.
Training methods instead tune open models on agent trajectories \citep{zeng2024agenttuning}, on contrasts between successes and failures \citep{song2024trial}, or across many environments \citep{xi2025agentgym}.
All of them ask the model for every action.
\ours{} keeps the model frozen and asks it only at decision points, which is why it needs far fewer calls (Table~\ref{tab:cost}).

\paragraph{Memory, skills and procedures.}
Experience-driven agents store verbal reflections \citep{shinn2023reflexion}, cross-task insights \citep{zhao2024expel}, reusable workflows \citep{wang2024awm}, an evolving cheatsheet \citep{suzgun2026dynamic} or playbook \citep{zhang2026ace}, or a skill bank refined with reinforcement learning \citep{xia2026skillrl}.
These memories are text that is placed in the prompt, so the model still produces every action.
Programs have long served as reusable policies \citep{liang2023code} and as libraries abstracted from solved tasks \citep{ellis2021dreamcoder}, and executable procedures correspond to procedural memory in the framework of \citet{sumers2024cognitive}.
Voyager \citep{wang2024voyager} is closest in spirit: it stores executable code skills.
Its skills are written by a strong proprietary model, however, while ours are induced from demonstrations and edited through credit-ordered, replay-validated patches.

\paragraph{Constraints and guards.}
Runtime guards check actions before execution, using hand-written rules \citep{wang2025agentspec}, rules from demonstrations and world knowledge \citep{liu2026ontoguard}, retrieved rules combined with memory \citep{yuan2026rpms}, or executable constraints that evolve from interaction \citep{zhao2026metaact}; shielding plays the same role in safe reinforcement learning \citep{alshiekh2018shielding}.
Our constraint is instead learned from interaction outcomes with a probe on the policy's own hidden states, in the spirit of probes that read truthfulness and latent knowledge from internal activations \citep{azaria2023internal,burns2023discovering,li2023inference}.

\section{Method}
\label{sec:method}

\subsection{Setting}
\label{sec:setting}
An agent receives a task instruction and interacts with a text environment for at most $T$ steps.
At step $t$ it emits an action $a_t$ and observes $o_{t+1}$; the episode ends with a binary success and, where available, a score.
We are given training tasks with expert demonstrations and a frozen backbone LLM $M$ (Qwen2.5-7B-Instruct).
All learning and model selection uses training tasks only; test tasks are run once with a frozen system (\S\ref{sec:exp}).

\subsection{Executable Procedures}
\label{sec:method-proc}
\paragraph{Induction.}
For each training demonstration we build a procedure $\proc$: a sequence of plan steps in which task-specific objects are lifted into slots (\emph{e.g.}, the substance to be measured).
Repeated observation actions are abstracted into \emph{measure-until-change} loops.
Movement between rooms is replaced by a navigation macro over a room graph that is also learned from training trajectories.
Procedures are grouped by task type; the library $\lib$ holds all of them.
Appendix~\ref{app:handwritten} gives the induction rules for each environment and separates the parts that are hand-written from those learned from training data.

\paragraph{Execution.}
At test time the controller retrieves the nearest training demonstration of the same task type, fills its slots by grounding them to objects in the current observation, and executes the plan.
The LLM is called in exactly three situations:
(1) at a \emph{decision point}, where the plan requires a choice the demonstration cannot determine, such as which object to focus on;
(2) for \emph{repair}, when an action fails;
(3) to \emph{finish}, when the plan is exhausted but the task is not done.
All other actions are produced without the model, which is why the number of LLM calls per episode is small (Table~\ref{tab:cost}).

\subsection{Outcome-Supervised Probes}
\label{sec:method-lch}
Learning from a failed episode requires knowing where it went wrong, but the environment returns only the final outcome.
Instead of asking the LLM to diagnose the failure in words, we train two light probes on the frozen policy's hidden states, both supervised only by episode outcomes.
The constraint head predicts whether an action ends the episode in failure; the sparse outcome gate decomposes an episode's failure over its steps.

\paragraph{Constraint head.}
Some actions end an episode immediately in failure; in \sw{}, focusing on the wrong object is the typical case.
Our controller, like prior agents, guards against them with hand-written rules (Appendix~\ref{app:handwritten}), which we treat as the upper bound a rule-free, learned constraint should reach on its own.

\emph{Labels.} We run the agent without any constraint on training tasks (with the task's own demonstration excluded from retrieval).
An executed action is labeled a \emph{violation} if the episode ends in failure immediately after it, and \emph{allowed} otherwise.
This yields 22{,}209 actions from 1{,}243 episodes, 408 of them violations, with no hand-written labeling rule.

\emph{Probe.} For a candidate action $a$ in context $x$, let $h_\ell(x,a)$ be the last-token hidden state of layer $\ell$ of the frozen policy $M$.
The head is a logistic probe
\begin{equation}
  p_{\text{viol}}(x,a) = \sigma\big(w^\top \tilde h_\ell(x,a) + b\big),
\end{equation}
where $\tilde h$ is standardized.
An action is blocked if $p_{\text{viol}} > \tau$, and the controller then falls back to the LLM or the next candidate.
We select layer $\ell{=}20$ and $\tau{=}0.9761$ on a held-out 20\% of training episodes by maximizing recall $-\,3\times$false-block rate (Appendix~\ref{app:lch}).
The learned head deploys without domain rules; where hand-written guards exist, it serves either as a rule-free alternative or stacked on top of them to catch failures they miss (\S\ref{sec:ablation}).

\paragraph{Sparse outcome gate.}
To assign credit for a failure, we train per-step failure gates on the same hidden states.
The gates $g_t = \sigma(u^\top \tilde h_{20}(x_t,a_t) + c)$ read the policy's hidden states and are trained with a noisy-OR episode likelihood:
\begin{equation}
  P(\text{fail}) = 1 - \prod_{t} (1 - g_t),
\end{equation}
\begin{equation}
  \mathcal{L} = \mathrm{BCE}\big(P(\text{fail}), y\big) + \lambda\, \overline{g} + \mu \lVert u \rVert_2^2 ,
\end{equation}
with $\lambda{=}0.01$, fixed before any experiment.
The L1 term $\lambda \overline{g}$ pushes the model to explain a failure with few steps.
Edits inherit credit from the steps they would change. Skipping plan step $k$ gets the maximum gate over all steps executed under $k$, including the LLM's grounding, repair and decision steps there. Dropping a slot substitution gets the maximum over actions that contain the substituted value, and switching the demonstration gets the mean gate of the episode. A composite edit in the large space gets the minimum credit of its parts. Edits are tried in decreasing credit order, at most $B$ per failure.

\subsection{Self-Evolution without Verbalization}
\label{sec:method-evo}
Procedures copied from a single demonstration can be wrong for a new task.
Evolution edits the library using failures on training tasks, and no step asks the LLM to write a patch, rule or reflection: edits are enumerated, ordered by the gate's credit (\S\ref{sec:method-lch}), and confirmed by execution.

\paragraph{Provenance and edits.}
During execution we record which component produced each action: the retrieved demonstration, each slot substitution, and each plan step.
For a failed episode, the candidate edits are: retrieve the 2nd or 3rd nearest demonstration instead; drop one slot substitution; or skip one executed plan step (12.7 candidates per failure on average).
An extended space adds swaps, duplications and all pairs of these (608 candidates per failure; \S\ref{sec:credit}).
An edit \emph{repairs} the failure if replaying the task with the edited procedure succeeds.

\paragraph{Patches.}
The first repairing edit becomes a patch on the demonstration that was used.
Patches are merged per demonstration and validated: every training episode that previously \emph{succeeded} with that demonstration is rerun with the patch, and a patch that breaks any of them is discarded.
Evolution can be iterated: round $k{+}1$ collects failures with the round-$k$ library.
Algorithm~\ref{alg:evolve} in Appendix~\ref{app:handwritten} summarizes one round.

\section{Experiments}
\label{sec:exp}

\subsection{Setup}
\paragraph{Environments.}
We use the official AgentGym \citep{xi2025agentgym} test splits of \tc{} (100 tasks), \alf{} \citep{shridhar2021alfworld}, \sw{} \citep{wang2022scienceworld} and \ws{} \citep{yao2022webshop} (200 tasks each).
Training tasks are split into disjoint train / dev / held-out parts; the test split is never used for development.
All methods share the step limits of 40 (\tc{}), 30 (\alf{}, \sw{}) and 10 (\ws{}) environment actions, where a macro counts every action it expands to; \ws{} uses AgentGym's index of 1{,}000 products.

\paragraph{Backbone and decoding.}
Every method uses Qwen2.5-7B-Instruct \citep{qwen2025qwen25}, served by vLLM \citep{kwon2023efficient} with temperature 0 and serial requests, so runs are deterministic.
Each configuration is run once on test with a frozen system.
All successes are verified by replaying the logged actions in a fresh environment.

\paragraph{Baselines.}
We compare with thirteen agents in three families: \emph{step-wise prompting} (ReAct, StateAct, ReflAct, ADaPT), \emph{learning from experience} (Reflexion with 2 trials, ExpeL, Dynamic Cheatsheet (DC), ACE, SkillRL) and \emph{rules and guards} (MetaAct \citep{zhao2026metaact}, RPMS, AgentSpec, OntoGuard), plus the backbone fine-tuned on AgentGym's expert trajectories (SFT) and further on its own explorations by RFT \citep{yuan2023scaling}, AgentEvol \citep{xi2025agentgym} and ETO \citep{song2024trial}. All run on the same environments and backbone (Appendix~\ref{app:positioning} summarizes how they differ).
Appendix~\ref{app:baselines} describes the shared harness and the porting of each method.

\begin{table*}[t]
\centering
\small
\setlength{\tabcolsep}{6pt}
\renewcommand{\arraystretch}{1.12}
\begin{tabular}{l>{\centering\arraybackslash}p{1.95cm}>{\centering\arraybackslash}p{1.95cm}>{\centering\arraybackslash}p{2.3cm}>{\centering\arraybackslash}p{2.35cm}}
\toprule
\rowcolor{cHead}
\textbf{Method} & \textcolor{cTC}{\envTC}~\textbf{\tc{}} & \textcolor{cALF}{\envALF}~\textbf{\alf{}} & \textcolor{cSW}{\envSW}~\textbf{\sw{}} & \textcolor{cWS}{\envWS}~\textbf{\ws{}} \\
\rowcolor{cHead}
{\scriptsize\textcolor{cInk2}{backbone}~\logoQwen~\textcolor{cInk2}{Qwen2.5-7B-Instruct}} & \textcolor{cInk2}{\scriptsize succ.\,/100} & \textcolor{cInk2}{\scriptsize succ.\,/200} & \textcolor{cInk2}{\scriptsize succ.\,/200} & \textcolor{cInk2}{\scriptsize score (succ.\,/200)} \\
\midrule
\grouprow{5}{\textcolor{grpClassic}{\ding{108}}~Step-wise prompting}
ReAct \citep{yao2023react} & 35 & 77 & 6 & 28.4 {\scriptsize(6)} \\
StateAct \citep{rozanov2024stateact} & 35 & 37 & 4 & 9.3 {\scriptsize(4)} \\
ReflAct \citep{kim2025reflact} & 32 & 15 & 6 & 23.7 {\scriptsize(19)} \\
ADaPT \citep{prasad2024adapt} & 39 & 78 & 10 & 15.3 {\scriptsize(5)} \\
\grouprow{5}{\textcolor{grpRecent}{\ding{108}}~Learning from experience}
Reflexion \citep{shinn2023reflexion} & 41 & 105 & 7 & 17.2 {\scriptsize(9)} \\
ExpeL \citep{zhao2024expel} & 33 & 95 & 4 & 22.5 {\scriptsize(2)} \\
DC \citep{suzgun2026dynamic} & 30 & 133 & 5 & 47.6 {\scriptsize(36)} \\
ACE \citep{zhang2026ace} & 33 & 116 & 5 & 45.7 {\scriptsize(28)} \\
SkillRL \citep{xia2026skillrl} & 30 & 91 & 10 & 54.2 {\scriptsize(42)} \\
\grouprow{5}{\textcolor{grpGuard}{\ding{108}}~Rules and guards}
MetaAct \citep{zhao2026metaact} & 46 & 96 & 12 & 30.1 {\scriptsize(17)} \\
RPMS \citep{yuan2026rpms} & 34 & 136 & 13 & 42.2 {\scriptsize(31)} \\
AgentSpec \citep{wang2025agentspec} & 18 & 46 & 0 & 0.0 {\scriptsize(0)} \\
OntoGuard \citep{liu2026ontoguard} & 24 & 8 & 0 & 12.9 {\scriptsize(10)} \\
\grouprow{5}{\textcolor{grpTuned}{\ding{108}}~Fine-tuned on trajectories (8.6k AgentTraj-L experts; RFT, AgentEvol, ETO: + own explorations)}
SFT \citep{xi2025agentgym} & 61 & 169 & 117 & 82.3 {\scriptsize(134)} \\
RFT \citep{yuan2023scaling} & 64 & 161 & \underline{129} & \underline{83.1} {\scriptsize(137)} \\
AgentEvol \citep{xi2025agentgym} & 62 & 164 & 116 & 82.2 {\scriptsize(129)} \\
ETO \citep{song2024trial} & \underline{68} & \underline{170} & 123 & 82.0 {\scriptsize(134)} \\
\midrule
\rowcolor{oursbg}
\textbf{\textcolor{cAcc}{\ours{}} (ours)} & \textbf{99}\gain{+31} & \textbf{190}\gain{+20} & 118\gain{$-$11} & \textbf{85.5}\gain{+2.4} {\scriptsize(\textbf{139})} \\
\bottomrule
\end{tabular}
\caption{\textbf{Test results with the same backbone} (Qwen2.5-7B-Instruct, greedy, one run). \underline{underlined}: best baseline; subscripts: gain of \ours{} over it. Fine-tuned models train the policy (Appendix~\ref{app:baselines}); \ours{} trains no policy weights. Without hand-written guard rules, the learned constraint head alone reaches 112/200 on \sw{} (\S\ref{sec:ablation}).}
\label{tab:main}
\end{table*}

\subsection{Main Results}
Table~\ref{tab:main} compares \ours{} with thirteen prompting agents and four fine-tuned models, all on the same backbone.
\ours{} solves 99\% of \tc{}, 95\% of \alf{} and 59\% of \sw{} test tasks, and it reaches a \ws{} score of 85.5.
The strongest prompting baseline in each environment is far behind: 46, 136, 13 and 54.2, respectively.
The gap is largest on \sw{}, with its long episodes: step-wise baselines fail there mostly by exhausting the step budget (\S\ref{sec:failmodes}), whereas procedures cover most steps without the model.
Demonstrations alone do not close the gap either: an expert demonstration of the same task type in ReAct's prompt raises it to 56, 125, 13 and 42.1, still far below executing demonstrations as procedures.
The fine-tuned models are the strongest baselines. Without training the policy, \ours{} is better than all of them on \tc{}, \alf{} and \ws{}. On \sw{}, RFT, trained also on its own successful explorations, solves 129 tasks against 118, with four times the LLM calls (Table~\ref{tab:cost}).\footnote{\sw{} assigns $-100$ to failed episodes. With negative scores clipped to 0, mean scores are 71.1 for \ours{}, 68.7--72.2 for fine-tuned models and at most 43.5 for prompting.}

\begin{table}[t]
\centering
\small
\renewcommand{\arraystretch}{1.05}
\begin{tabular}{llccc}
\toprule
\rowcolor{cHead}
\textbf{Env} & \textbf{Method} & \textbf{Succ.} & \textbf{\faRobot{} calls} & \textbf{Tokens (k)} \\
\midrule
\rowcolor{oursbg}\cellcolor{white} & \ours{} & \textbf{118} & \textbf{4.8} & \textbf{4.8} \\
 \cellcolor{white} & fine-tuned & 116--129 & 20--21 & 28--30 \\
 \multirow{-3}{*}{\envSW} & prompting & 4--10 & 24--54 & 32--107 \\
\midrule
\rowcolor{oursbg}\cellcolor{white} & \ours{} & \textbf{190} & \textbf{0.1} & \textbf{$<$0.1} \\
 \cellcolor{white} & fine-tuned & 161--170 & 15--16 & 15--16 \\
 \multirow{-3}{*}{\envALF} & prompting & 37--105 & 22--40 & 25--62 \\
\midrule
\rowcolor{oursbg}\cellcolor{white} & \ours{} & \textbf{139} & \textbf{0} & \textbf{0} \\
 \cellcolor{white} & fine-tuned & 129--137 & 5.0--5.1 & 6.2--6.4 \\
 \multirow{-3}{*}{\envWS} & prompting & 2--9 & 7.7--17 & 18--41 \\
\bottomrule
\end{tabular}
\caption{\textbf{Inference cost per test episode} (\envSW{} \sw{}, \envALF{} \alf{}, \envWS{} \ws{}; \faRobot{}: LLM calls). Prompting ranges are over ReAct, StateAct, Reflexion, ADaPT and ExpeL; fine-tuned: SFT, RFT, AgentEvol and ETO of Table~\ref{tab:main}.}
\label{tab:cost}
\end{table}

\paragraph{Cost.}
Table~\ref{tab:cost} shows that \ours{} calls the LLM 4.8 times per \sw{} episode, compared with 24--54 times for the prompting baselines and about 20 for the fine-tuned models, and almost never on \alf{} and \ws{}. A \sw{} episode costs 4.8k tokens, against 28k--30k for the fine-tuned models and 32k--107k for prompting.

\paragraph{Other backbones.}
\begin{table}[t]
\centering
\footnotesize
\setlength{\tabcolsep}{3.2pt}
\renewcommand{\arraystretch}{1.05}
\begin{tabular}{lccccc}
\toprule
\rowcolor{cHead}
\textbf{Backbone} & \textbf{Ours} & ReAct & Refl. & DC & RPMS \\
\midrule
\multicolumn{6}{l}{\envSW~\textbf{\sw{}}} \\
\logoQwen~Qwen2.5-7B & \textbf{118} & 6 & 7 & 5 & 13 \\
\logoMicrosoft~phi-4 & \textbf{123} & 11 & 22 & 9 & 17 \\
\logoMistral~Mistral-7B & \textbf{99} & 0 & 0 & 0 & 1 \\
\logoIBM~Granite-3.3-8B & \textbf{91} & 0 & 0 & 1 & 17 \\
\logoAI~OLMo-3-7B & \textbf{106} & 0 & 0 & 0 & 2 \\
\midrule
\multicolumn{6}{l}{\envALF~\textbf{\alf{}}} \\
\logoQwen~Qwen2.5-7B & \textbf{190} & 77 & 105 & 133 & 136 \\
\logoMicrosoft~phi-4 & \textbf{189} & 0 & 0 & 9 & 22 \\
\logoMistral~Mistral-7B & \textbf{191} & 0 & 0 & 19 & 32 \\
\logoIBM~Granite-3.3-8B & \textbf{190} & 0 & 0 & 27 & 65 \\
\logoAI~OLMo-3-7B & \textbf{190} & 0 & 0 & 10 & 39 \\
\bottomrule
\end{tabular}
\caption{\textbf{Backbones from five model families} (test successes out of 200; Refl.: Reflexion). \ours{} is reused without retuning, and its constraint head still reads the Qwen2.5-7B encoder. All differences to \ours{}: $p<10^{-11}$.}
\label{tab:backbone}
\end{table}
We swap the backbone for four models from other families, keeping every component and hyperparameter fixed (Table~\ref{tab:backbone}).
\ours{} solves 91--123 \sw{} and 189--191 \alf{} test tasks with all of them; phi-4 is slightly better than Qwen2.5-7B on \sw{} (123 vs.\ 118).
Step-wise prompting does not transfer: apart from phi-4 on \sw{}, ReAct and Reflexion solve no task with any of the new backbones, and normalizing the format of their actions does not change this (Appendix~\ref{app:baselines}).
The memory-based DC and RPMS fare somewhat better, reaching 9--65 \alf{} tasks, but they also fall well short of \ours{} and solve at most 17 \sw{} tasks; ACE and ExpeL behave alike (Table~\ref{tab:backbone-more}). The cost advantage also carries over: with every backbone, \ours{} makes 4.6--7.1 LLM calls per \sw{} episode, against 53.8--61 for Reflexion (Appendix~\ref{app:baselines}).

\subsection{Ablations}
\label{sec:ablation}

\begin{figure}[t]
  \centering
  \includegraphics[width=\linewidth]{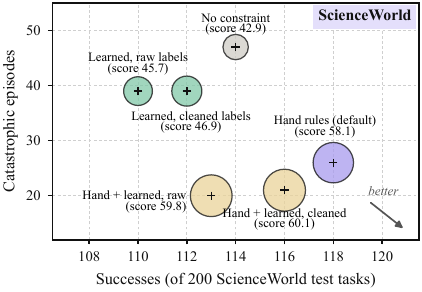}
  \caption{\textbf{Learned constraint vs.\ the hand-rule upper bound} (\sw{} test, 200 tasks). Bubble area: mean score; catastrophic episodes end with a negative score. Hand rules (violet) are the default and the upper bound for a rule-free constraint; the learned heads (teal) use no rules. Catastrophic episodes fall from 47 without constraints to 39 with either learned head, 26 with hand rules and 20--21 with both.}

  \label{fig:constraints}
\end{figure}

\begin{table}[t]
\centering
\small
\renewcommand{\arraystretch}{1.05}
\begin{tabular}{lc}
\toprule
\rowcolor{cHead}
\textbf{Configuration} (\envSW~\sw{} test) & \textbf{Succ.} \\
\midrule
\rowcolor{oursbg}
\ours{} & \textbf{118} \\
\grouprow{2}{Learning from failure (vs.\ \ours{})}
w/o self-evolution & 107\down{$-$11} \\
w/o action constraint & 114\down{$-$4} \\
learned instead of hand guard & 112\down{$-$6} \\
\grouprow{2}{Procedures (vs.\ unevolved, 98)}
w/o navigation macro & 45\down{$-$53} \\
w/o slot lifting & 54\down{$-$44} \\
w/o LLM at decision points & 74\down{$-$24} \\
zero LLM calls & 60\down{$-$38} \\
\bottomrule
\end{tabular}
\caption{\textbf{Ablations} of the key components on \sw{} test (one run each). Procedure ablations start from the unevolved system with hand and learned guards (98).}
\label{tab:ablation}
\end{table}

\paragraph{Procedures and decision points.}
Removing the navigation macro or slot lifting causes the steepest drops (98$\to$45 and 54; Table~\ref{tab:ablation}).
Even with zero LLM calls, induced procedures solve 60 tasks---ten times more than ReAct---and decision-point LLM calls add 24 more, showing that both procedural reuse and targeted model decisions drive performance.

\paragraph{Evolution.}
With the guard fixed at the hand rules, evolution raises success from 107 to 118, a gain of 10--14 in each of three sampled seeds. With the learned constraint it adds 15 (98$\to$113), in line with 293 held-out training tasks (115$\to$134). Replay validation keeps the library compact and regression-free (58 instead of 79 patched demonstrations on \sw{}, and preventing a 39-task drop from unvalidated edits on \ws{}; Appendix~\ref{app:wsevo}).

\paragraph{Learned constraints against the hand-rule upper bound.}
The guards act mostly on catastrophic episodes, which end with a negative score (Figure~\ref{fig:constraints}). Hand rules, the upper bound, cut them from 47 to 26; the learned head, with no rules, cuts them to 39, recovering 38\% of the gap. With labels cleaned by a data-driven rule, it reaches 112 successes alone (hand rules: 118). Stacked on the hand rules, it catches catastrophic actions they miss (26$\to$20--21 such episodes; mean score 58.1$\to$60.1). Reading the hidden state pays off: at a 0.2\% false-block rate, the head catches 68\% of violations, against 40\% for a lookup table of past violations and 20\% for TF-IDF on the action text. The same ordering holds in the other environments (Appendix~\ref{app:wsevo}): on \ws{}, a buy-decision head solves 423 of 600 held-out tasks with hidden states and 396 with text, and on \alf{} a search-order head ranks a correct receptacle first in 66.1\% of searches (text 54.5\%, count prior 52.7\%).

\section{Analysis}
\label{sec:analysis}

\subsection{Does Credit Help Evolution?}
\label{sec:credit}

\begin{figure}[t]
  \centering
  \includegraphics[width=\linewidth]{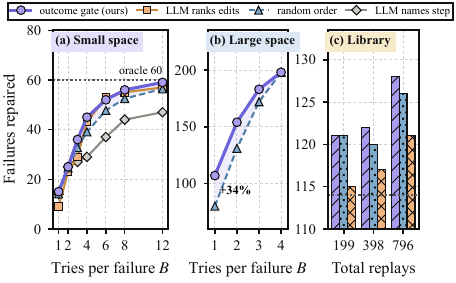}
  \caption{\textbf{Credit makes repair search cheaper.} (a) Failures repaired within $B$ tries; band: gain of the outcome gate over random order; \emph{LLM ranks edits / names step}: orders from the backbone's own diagnosis. (b) In a 48$\times$ larger edit space, the gate repairs 34\% more failures on the first try; the orders tie at four. (c) Held-out successes (of 293; dotted: 114 without evolution) of the library evolved at a fixed total of 199, 398 and 796 replays, ordered by gate, random or LLM ranking.}
  \label{fig:budget}
\end{figure}

We ask two questions of the credit gate: does it reduce the number of tries needed to find a repair, and does a cheaper search lead to a better evolved library?

\begin{table}[t]
\centering
\small
\renewcommand{\arraystretch}{1.05}
\setlength{\tabcolsep}{4.5pt}
\begin{tabular}{lcccc}
\toprule
\rowcolor{cHead}
\textbf{Repair order} & $B{=}1$ & $B{=}3$ & $B{=}4$ & $B{=}12$ \\
\midrule
\rowcolor{oursbg}
outcome gate (ours) & 15 & \textbf{36} & \textbf{45} & \textbf{59} \\
Qwen2.5-7B ranks edits & 9 & 29 & 43 & 57 \\
Qwen2.5-7B names step & 14 & 27 & 29 & 47 \\
phi-4 ranks edits & \textbf{18} & 31 & 43 & 55 \\
phi-4 names step & 15 & 27 & 29 & 48 \\
random (expected) & 14.1 & 32.7 & 39.1 & 56.4 \\
\bottomrule
\end{tabular}
\caption{\textbf{Credit vs.\ self-diagnosis.} Failures repaired within $B$ tries (of 60 repairable \sw{} training failures, small edit space) when edits are ordered by the outcome gate, by the LLM's own diagnosis, or at random.}
\label{tab:diag}
\end{table}

\paragraph{Credit makes the search cheaper.}
In the small edit space, where every candidate was executed, the gate needs 3.57 tries on average to find the first repair, compared with 4.37 for random order, 4.43 for ranking by \lch{}, and 6.53 for most-recent-step-first (Figure~\ref{fig:budget}a); an oracle that always tries a repairing edit first needs one.
A natural alternative to learned credit is to let the LLM diagnose the failure itself.
When the backbone reads the failed trajectory and ranks the candidate edits, it needs 4.23 tries, close to random; when it names the faulty step and edits are tried outward from there, 6.30, as the step it names is often not the one to skip. A stronger diagnoser does not help: phi-4 needs 4.45 and 6.20 tries. Neither model's diagnosis beats random order beyond the first try, while the gate repairs the most failures from three tries on (Table~\ref{tab:diag}; prompts in Appendix~\ref{app:lambda}).
In the large space, the gate repairs 107 failures on the first try, 34\% more than random order and simple-edits-first (80 each; Figure~\ref{fig:budget}b). Figure~\ref{fig:case} (Appendix~\ref{app:more}) shows the gate on one failure.
\paragraph{Credit under tight replay budgets.}
At a fixed total of 199, 398 and 796 search replays ($B{=}1,2,4$), one round of gate-ordered evolution yields libraries with 121, 122 and 128 held-out successes (of 293; 114 without evolution), at least matching random order (121, 120, 126) and ahead of LLM self-diagnosis (115, 117, 121; Figure~\ref{fig:budget}c, Appendix~\ref{app:lambda}).
When allowed a second full round of search, the two orders converge to comparable libraries on test (113 vs.\ 112), as replay validation filters out task-specific edits---most notably patches that skip a \emph{focus} step (20 before validation, 8 after)---shifting the remaining bottleneck from search efficiency to patch generalization.

\subsection{What Does Evolution Change?}
\label{sec:what-evolves}
\begin{figure}[t]
  \centering
  \includegraphics[width=\linewidth]{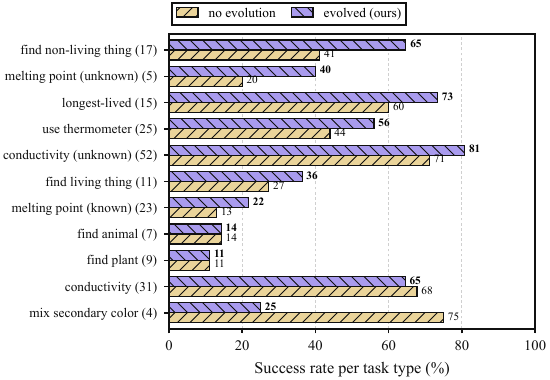}
  \caption{\textbf{Evolution helps most on long procedures.} \sw{} test success per task type (task count in parentheses) before and after evolution. Types with fewer than 4 test tasks are omitted.}
  \label{fig:types}
\end{figure}
The round-2 library patches 61 demonstrations: it excludes 24 of them from retrieval and skips 47 plan steps.
The steps skipped most often are measurement loops (11), focus actions (10) and wire connections (8).
Gains concentrate on long procedures, such as testing the conductivity of an unknown substance (37$\to$42), thermometer use (11$\to$14) and melting points (3$\to$5).
Per task type (Figure~\ref{fig:types}), evolution improves 7 of 11 types, with the largest gains on long procedures.
On \ws{}, verified evolution of the query, visit order and commit rule raises test success from 139 to 141 (Appendix~\ref{app:wsevo}).

\subsection{How Many Demonstrations Are Needed?}
\label{sec:transfer}
\begin{figure}[t]
  \centering
  \includegraphics[width=\linewidth]{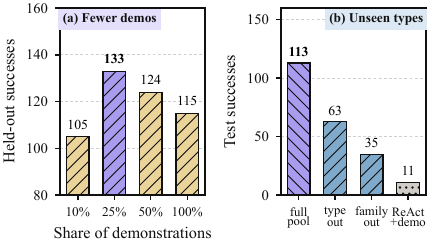}
  \caption{\textbf{How much demonstration data \ours{} needs} (\sw{}). (a) Held-out successes (293 training tasks, no evolution) with a random share of the 634 demonstrations as the retrieval pool. (b) Test successes when all demonstrations of the task's type or family are removed; ReAct with a same-type demonstration in its prompt for reference.}
  \label{fig:data}
\end{figure}
Procedures are induced from demonstrations, so we vary both how many the library holds and whether it covers the test task's type.
With 10\%, 25\%, 50\% or all \sw{} demonstrations in the pool, the unevolved system solves 105, 133, 124 and 115 of 293 held-out tasks (Figure~\ref{fig:data}a): 10\% already retains most performance and 25\% saturates coverage, while extra demos add redundant variants for lexical retrieval---consistent with evolution pruning 24 demonstrations (\S\ref{sec:what-evolves}).
Removing all demonstrations of a test task's type, or of its whole family (\emph{e.g.}, every \texttt{test-*} type), lowers the evolved system with the learned constraint from 113 to 63 and 35 test successes, still above ReAct with demonstrations in its prompt (11; Figure~\ref{fig:data}b).
Transfer needs a close neighbor: unknown-substance conductivity keeps 36 of 42, while thermometer use, which has no sibling type, falls from 14 to 0 (Appendix~\ref{app:transfer}).

\subsection{Failure Modes and the Decision LLM}
\label{sec:failmodes}
ReAct fails on 194 of 200 \sw{} test tasks, 171 of them by reaching the step limit.
\ours{} fails on 87: 68 reach the step limit and 19 end early in failure (Figure~\ref{fig:failures} in Appendix~\ref{app:more}).
Procedures thus turn most of the step-limit failures of step-wise prompting into successes, and evolution removes a further 12 of them (80$\to$68).
The model at the decision points matters as well.
Replacing Qwen2.5-7B there with the SFT or RFT model of Table~\ref{tab:main} lowers \sw{} success from 118 to 82 and 86 (7 and 6 wins, 43 and 39 losses), below the same models as ReAct agents (117, 129): training on full trajectories does not make a model a better decision-maker inside a procedure, where it sees only the choice at hand.

\section{Conclusion}
We presented \ours{}, in which executable procedures do most of the acting and the LLM is consulted only to decide, repair or finish.
Without training the policy, it beats prompting baselines and a fine-tuned model on four AgentGym environments at a fraction of their cost, across five model families.
Outcome-supervised probes locate failures where the LLM's own diagnosis does not, and bring a rule-free constraint close to hand-written guards.
With fault localization handled by outcome-supervised probes, the next bottleneck for self-evolving procedures is making patches generalize.

\bibliography{custom}

\appendix
\section{Positioning Against Related Agents}
\label{app:positioning}
\begin{table*}[h]
\centering
\footnotesize
\setlength{\tabcolsep}{2pt}
\renewcommand{\arraystretch}{1.12}
\begin{tabular}{l*{17}{>{\centering\arraybackslash}p{0.24in}}}
\toprule
 & \multicolumn{4}{c}{\textit{Step-wise prompting}} & \multicolumn{7}{c}{\textit{Experience, memory and skills}} & \multicolumn{3}{c}{\textit{Rules and guards}} & \multicolumn{2}{c}{\textit{Fine-tuned}} & \\
\cmidrule(lr){2-5}\cmidrule(lr){6-12}\cmidrule(lr){13-15}\cmidrule(lr){16-17}
 & \rotatebox{90}{ReAct} & \rotatebox{90}{StateAct} & \rotatebox{90}{ReflAct} & \rotatebox{90}{ADaPT} & \rotatebox{90}{Reflexion} & \rotatebox{90}{ExpeL} & \rotatebox{90}{AWM} & \rotatebox{90}{Voyager} & \rotatebox{90}{DC} & \rotatebox{90}{ACE} & \rotatebox{90}{SkillRL} & \rotatebox{90}{RPMS} & \rotatebox{90}{AgentSpec} & \rotatebox{90}{OntoGuard} & \rotatebox{90}{AgentTuning} & \rotatebox{90}{ETO} & \rotatebox{90}{\textbf{\ours{}}} \\
\midrule
Few LLM calls & \no & \no & \no & \no & \no & \no & \no & \half & \no & \no & \no & \no & \no & \no & \no & \no & \cellcolor{oursbg}\yes \\
Evolving memory & \no & \no & \no & \no & \half & \yes & \yes & \yes & \yes & \yes & \yes & \yes & \no & \no & \no & \no & \cellcolor{oursbg}\yes \\
Executable procedures & \no & \no & \no & \no & \no & \no & \half & \yes & \no & \no & \no & \no & \no & \no & \no & \no & \cellcolor{oursbg}\yes \\
Action constraints & \no & \no & \no & \no & \no & \no & \no & \no & \no & \no & \no & \yes & \yes & \yes & \no & \no & \cellcolor{oursbg}\yes \\
Learned constraints & \no & \no & \no & \no & \no & \no & \no & \no & \no & \no & \no & \no & \no & \half & \no & \no & \cellcolor{oursbg}\yes \\
Frozen LLM & \yes & \yes & \yes & \yes & \yes & \yes & \yes & \yes & \yes & \yes & \no & \yes & \yes & \yes & \no & \no & \cellcolor{oursbg}\yes \\
\bottomrule
\end{tabular}
\caption{\textbf{Positioning against related agents} (citations in \S\ref{sec:related}). \emph{Few LLM calls}: most actions are produced without the LLM. \emph{Evolving memory}: a store of experience, skills or rules updated from interaction. \emph{Executable procedures}: reusable procedures executed as programs. \emph{Action constraints}: actions are checked before execution; \emph{learned}: the check is learned from interaction outcomes. \emph{Frozen LLM}: no weight updates of the policy. \half: partially (Reflexion reflects within one task; AWM reuses workflows as prompts; Voyager calls the LLM per task, not per action; OntoGuard derives rules from demonstrations).}
\label{tab:positioning}
\end{table*}

\section{Procedure Induction and Controller Details}
\label{app:handwritten}
\paragraph{\sw{}.} The library holds 30 gold demonstrations per task type from training variations (634 in total). A test task retrieves the demonstration whose task text has the highest word-level Jaccard similarity. Slots come from a word-level diff of the two task texts: every replaced span becomes a substitution, applied longest first to every plan step. A pair of actions repeated two or more times becomes a loop that repeats the action and its observation until the observation changes or a temperature in the task is exceeded. Consecutive door and room moves become a navigation macro over a room graph whose edges are rooms visited one after another in training demonstrations; at test time it expands to the shortest path, one action per room.
\paragraph{\alf{}.} Each training game's high-level plan is abstracted by replacing its arguments with roles (object, target, other receptacles by class); the most frequent abstract plan per task type is that type's procedure. The location before picking up the object becomes a search, which visits receptacle classes in the order of how often training plans took the object class from them.
\paragraph{\ws{}.} The goal template (description, options, price limit) is parsed into slots. Purchases simulated on 300 training goals fix the query form and the visit order and fit a least-squares scorer over 11 features of an opened item.
\paragraph{\tc{}.} No step-by-step demonstrations are used. A lifted effect model (effects, preconditions and obtainability per verb and argument role) is learned from interaction feedback on training tasks and solved by a planner.

\begin{table}[h]
\centering
\scriptsize
\setlength{\tabcolsep}{3pt}
\renewcommand{\arraystretch}{1.1}
\begin{tabular}{>{\raggedright\arraybackslash}p{1.35cm}>{\raggedright\arraybackslash}p{2.75cm}>{\raggedright\arraybackslash}p{2.5cm}}
\toprule
 & \textbf{Hand-written} & \textbf{Learned from training data} \\
\midrule
\sw{} & observation parser; table of 11 failure messages; object grounding by word overlap; renaming within a kind (wires, bulbs, boxes); focus guard and repeated-focus skip; decision point for colored boxes; loop stop rule; at most 2 repairs, then LLM finish & demonstration library and retrieval; slot substitutions; navigation macro and room graph; loops; constraint head; outcome gate; evolved patches \\
\addlinespace
\alf{} & goal parser (10 patterns, 6 task types); one executor per high-level action; at most 3 LLM calls per stage when stuck & abstract procedure per task type; location prior \\
\addlinespace
\ws{} & goal-template parser; option matching; visit policy under the step budget; commit rule (buy the first affordable item offering every requested option) & query form and visit order; item scorer (from simulated purchases) \\
\addlinespace
\tc{} & action parser; planner & effect model, preconditions, obtainability, ingredient grounding \\
\bottomrule
\end{tabular}
\caption{What is hand-written and what is learned from training data in each controller.}
\label{tab:handwritten}
\end{table}

\begin{algorithm}[h]
\caption{One round of self-evolution}
\label{alg:evolve}
\small
\begin{algorithmic}[1]
\Require library $\lib$, training tasks $S$, budget $B$, outcome gate $g$
\State run the controller with $\lib$ on $S$; record outcome, demonstration $d$ and provenance of every action
\For{each failed episode $e$}
  \State candidates $\gets$ \{2nd/3rd nearest demo\} $\cup$ \{drop one slot\} $\cup$ \{skip one executed step\}
  \State score each candidate by the gate values of the actions it would change
  \For{the $B$ highest-scoring candidates}
    \State replay the task with the edited procedure
    \If{the task succeeds} record the edit as a patch on $d$; \textbf{break} \EndIf
  \EndFor
\EndFor
\State merge patches per demonstration
\For{each patched demonstration $d$}
  \State replay every training episode that succeeded with $d$; discard the patch if any now fails
\EndFor
\State \Return $\lib$ with the validated patches
\end{algorithmic}
\end{algorithm}

\section{Constraint Head Details}
\label{app:lch}
The constraint head and the outcome gate capture complementary signals: directly thresholding the gate's credit as an action constraint yields zero recall at a 0.2\% false-block rate, because the gate localizes the faulty \emph{component} across an episode rather than an immediately inadmissible \emph{action}.
\begin{table}[h]
\centering\small
\begin{tabular}{lccc}
\toprule
Layer & AUC & Recall & False-block \\
\midrule
14 & 0.994 & 0.92 & 1.9\% \\
\textbf{20} & \textbf{0.995} & 0.92 & \textbf{1.6\%} \\
27 (last) & 0.972 & 0.92 & 2.3\% \\
\bottomrule
\end{tabular}
\caption{\lch{} layer choice, held-out 20\% of training episodes.}
\label{tab:lch-layer}
\end{table}

\begin{table}[h]
\centering\small
\begin{tabular}{lccc}
\toprule
$\tau$ & Recall & False-block & Held-out succ. \\
\midrule
0.90 & 1.000 & 1.4\% & 121 \\
0.95 & 0.973 & 0.62\% & 130 \\
\textbf{0.9761} & 0.853 & 0.09\% & 134 \\
0.99 & 0.707 & 0.02\% & 136 \\
0.995 & 0.587 & 0.00\% & 136 \\
\bottomrule
\end{tabular}
\caption{Threshold $\tau$: offline recall / false-block, and online successes on 293 held-out training tasks.}
\label{tab:lch-tau}
\end{table}

\section{Credit Gate: Sparsity and LLM Self-Diagnosis}
\label{app:lambda}
\begin{table}[h]
\centering\small
\begin{tabular}{lccccc}
\toprule
$\lambda$ & gates$>$0.5 & tries & @1 & @4 & AUC \\
\midrule
0 & 14.7\% & 3.57 & 15 & 45 & 0.571 \\
0.001 & 14.7\% & 3.57 & 15 & 45 & 0.570 \\
\textbf{0.01} & 14.5\% & 3.57 & 15 & 45 & 0.570 \\
0.1 & 12.4\% & 3.47 & 16 & 45 & 0.585 \\
1.0 & 4.4\% & 3.23 & 15 & 47 & 0.613 \\
\bottomrule
\end{tabular}
\caption{L1 weight of the gate (small edit space). tries: mean tries to first repair; @$B$: repairs within $B$ tries; AUC: probability that a repairing edit is ranked above a non-repairing one.}
\label{tab:lambda}
\end{table}

\begin{figure*}[t]
  \centering
  \includegraphics[width=0.85\linewidth]{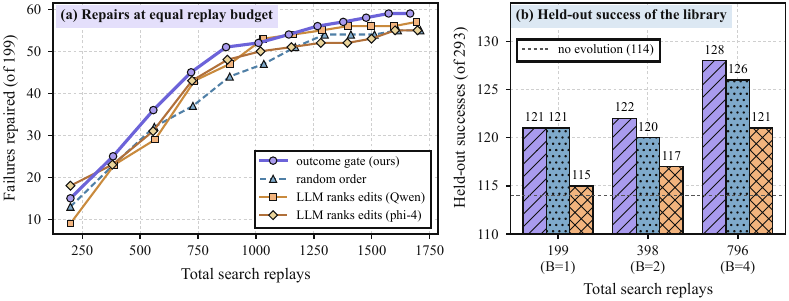}
  \caption{\textbf{Fixed total replay budget} (\sw{}, one round of evolution on 199 training failures). (a) Training failures repaired against the total number of search replays. (b) Held-out successes (of 293) of the libraries evolved with $B{=}1,2,4$ tries per failure.}
  \label{fig:fixedbudget}
\end{figure*}

\paragraph{LLM self-diagnosis.} The diagnoser (Qwen2.5-7B or phi-4) receives the task, the failed trajectory and the list of candidate edits. In \emph{rank}, it orders all candidates; in \emph{name step}, it names the faulty plan step and edits are tried in order of their distance from that step. Replies may be up to 1{,}024 tokens; a reply without a final answer gets one follow-up turn asking only for it. 125 (Qwen2.5-7B) and 131 (phi-4) of 199 rankings list every candidate; omitted candidates are appended in a fixed random order. Table~\ref{tab:diag} lists the failures repaired within $B$ tries.
When these orders drive one round of evolution ($B{=}2$, 293 held-out training tasks, starting from 114 without evolution), gate order reaches 122, random order 120, Qwen2.5-7B's ranking 117 and phi-4's 118; the LLM-ordered libraries keep 14 and 17 patched demonstrations, against 20 for gate order. As neither LLM order improves on gate order on held-out tasks, they are not run on test.
Figure~\ref{fig:fixedbudget} extends this comparison to fixed total budgets. Offline (a), the gate repairs the most training failures between about 400 and 1{,}300 total replays; phi-4's ranking is ahead at the smallest budget (18 vs.\ 15 of 199), and all orders reach 55--59. On held-out tasks (b), the gate-ordered library is best or tied at every budget.

\section{Baseline Implementation}
\label{app:baselines}
\paragraph{Shared harness.} ReAct, StateAct, Reflexion (2 trials), ADaPT (depth at most 3) and ExpeL (insights from 40 training tasks, at most 8 insights, 2 retrieved successful trajectories) share AgentGym's environment clients, task instructions, official ReAct action parser and the step limits above. All methods decode greedily (temperature 0, at most 256 new tokens, 8{,}192-token context) from a serial vLLM server; an episode whose input exceeds the context counts as a failure.
\paragraph{Prompt layout.} Reflexion's reflection is placed after the task, ExpeL's insights and examples precede the format instructions, and ADaPT continues after its top-level executor reports ``done''. The \tc{} client's character filter is applied to \tc{} only.
\paragraph{Released implementations.} For the other agents we use each method's released implementation and replace only the environment layer. \sw{} in AgentGym has no teleport action, so prompts mention moving through doors instead, and a \texttt{teleport to} produced by a method is executed as a walk along the room graph, with every action counted. Methods that need the list of admissible \sw{} actions read it from a read-only endpoint added to the AgentGym server, and \alf{} methods run with grounding and the admissible action list shown. Temperature is set to 0 throughout, over-long inputs count as failures, and the step limit is enforced by the adapter. Each method learns as in its paper: ACE and DC learn online over the test stream, and the memories, rules and knowledge bases of RPMS, AgentSpec, OntoGuard, SkillRL and MetaAct are rebuilt with Qwen2.5-7B on our training split. SkillRL uses the same backbone in place of a stronger teacher.
\paragraph{phi-4 runs.} All phi-4 runs cover the full 200 test episodes. On \alf{}, phi-4 under ReAct and Reflexion prompting often prefixes its actions with formatting marks such as \texttt{**} (23\% of Reflexion's actions). Stripping such marks and normalizing object names before parsing leaves the results unchanged (\sw{}: ReAct 11, Reflexion 23; \alf{}: 0 and 0), so the failures are behavioral rather than a parsing artifact. The same holds for the other new backbones. With the 14B model, \ours{} on \sw{} averages 4.6 LLM calls and 4.8k tokens per episode, against 53.8 calls and 113k tokens for Reflexion. A variant that also stacks the learned constraint on the hand guard solves 121 \sw{} test tasks, on par with the main configuration (123).

\paragraph{Other backbones.} Granite-3.3-8B-Instruct, Mistral-7B-Instruct-v0.3 and OLMo-3-7B-Instruct are served with the same prompts and harness. With them, \ours{} on \sw{} makes 5.7--7.1 LLM calls per episode (Reflexion 55--61). Granite Reflexion fails all 200 episodes in both environments.

\paragraph{Fine-tuned baselines.} SFT trains a LoRA adapter \citep{hu2022lora} (rank 16) on the 8{,}608 AgentTraj-L expert dialogues left after removing every task of our test and development splits (2 epochs, learning rate $10^{-4}$). RFT, AgentEvol and ETO start from it and share one exploration budget: 1{,}600 sampled episodes (temperature 0.7) per environment on 400 training tasks that have an expert trajectory (319 on \tc{}). RFT samples 4 episodes per task with the SFT model and retrains on the expert dialogues plus all 3{,}236 distinct successes. AgentEvol runs two iterations of 2 samples per task, each retraining from the base model on the expert dialogues and the successes of the current policy. ETO runs two DPO iterations ($\beta=0.1$) that pair every failed sample with the task's expert trajectory, with the SFT model as reference; we use a learning rate of $10^{-6}$, since with $10^{-5}$ the first iteration already lowered \sw{} exploration successes from about 210 to 90 of 400. All four are evaluated as ReAct agents in the AgentTraj prompt format with the harness above.

\begin{table}[t]
\centering
\footnotesize
\setlength{\tabcolsep}{4pt}
\renewcommand{\arraystretch}{1.05}
\begin{tabular}{lccc}
\toprule
\textbf{Backbone} & \textbf{Ours} & ACE & ExpeL \\
\midrule
\multicolumn{4}{l}{\envSW~\textbf{\sw{}}} \\
\logoQwen~Qwen2.5-7B & \textbf{118} & 5 & 4 \\
\logoMicrosoft~phi-4 & \textbf{123} & 2 & 24 \\
\logoMistral~Mistral-7B & \textbf{99} & 0 & 0 \\
\logoIBM~Granite-3.3-8B & \textbf{91} & 5 & 0 \\
\logoAI~OLMo-3-7B & \textbf{106} & 2 & 1 \\
\midrule
\multicolumn{4}{l}{\envALF~\textbf{\alf{}}} \\
\logoQwen~Qwen2.5-7B & \textbf{190} & 116 & 95 \\
\logoMicrosoft~phi-4 & \textbf{189} & 9 & 0 \\
\logoMistral~Mistral-7B & \textbf{191} & 14 & 0 \\
\logoIBM~Granite-3.3-8B & \textbf{190} & 31 & 0 \\
\logoAI~OLMo-3-7B & \textbf{190} & 2 & 0 \\
\bottomrule
\end{tabular}
\caption{\textbf{ACE and ExpeL on the five backbones} (test successes out of 200). Qwen2.5-7B rows repeat Table~\ref{tab:main}; the other backbones use the harness and settings of Table~\ref{tab:backbone}.}
\label{tab:backbone-more}
\end{table}

\paragraph{ACE and ExpeL on other backbones.} The two learning-from-experience baselines follow the pattern of DC and RPMS (Table~\ref{tab:backbone-more}). ACE, which reaches 116 \alf{} tasks with Qwen2.5-7B, solves 2--31 with the other backbones, and ExpeL solves at most one \alf{} task with any of them. On \sw{} both stay at 0--5 tasks, except ExpeL with phi-4 (24).

\paragraph{Published numbers.} On the same AgentGym test sets, \citet{xi2025agentgym} report ReAct-style prompting success rates of 26\% (\alf{}), 47\% (\tc{}) and 12.5\% (\ws{}) for GPT-3.5-Turbo and 67.5\%, 77\% and 15.5\% for GPT-4-Turbo, with \sw{} rewards of 7.6 and 14.4. Our Qwen2.5-7B ReAct agent reaches 38.5\%, 35\% (with a 40-step instead of 20-step limit on \tc{}) and 3.0\% (\ws{} reward 28.4), and a clipped \sw{} score of 9.9, in the same range as these models.

\paragraph{ReflAct.} Parsing ReflAct's outputs leniently (accepting the action wherever it appears in the reply) gives the same results as the authors' strict parser (\alf{} 15, \sw{} 6). \citet{kim2025reflact} report 60.5\% on \alf{} with Llama-3.1-8B on a different 134-game split, against 29.1\% for ReAct; with the authors' code, our backbone and our split, ReflAct solves 7.5\% (15 of 200 games) while ReAct solves 38.5\%.

\paragraph{AgentSpec.} AgentSpec runs with the rule set released with MetaAct \citep{zhao2026metaact} on all four test sets.

\section{Additional Analyses}
\label{app:more}
\begin{figure*}[h]
  \centering
  \includegraphics[width=\textwidth]{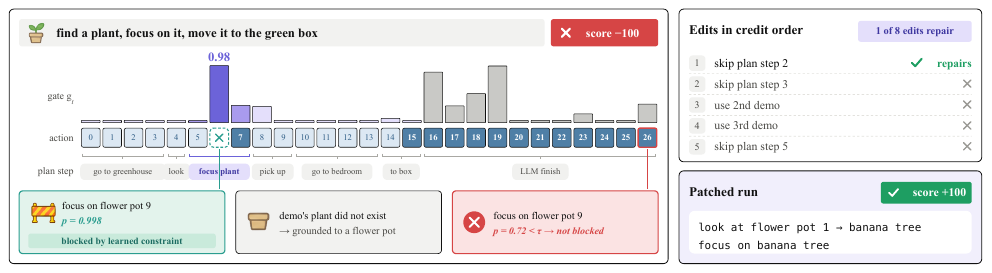}
  \caption{\textbf{Credit on a real failure.} Retrieval grounded the demonstration's plant to a flower pot. The constraint head blocks focusing on the pot at $t{=}6$ ($p{=}0.998$), but the LLM focuses on it again at $t{=}26$ ($p{=}0.72<\tau$) and the episode fails. The gate puts the most credit on the focus step ($g{=}0.98$); skipping it is the only repairing edit of 8 and is ranked first, and the patched run focuses on a banana tree instead.}
  \label{fig:case}
\end{figure*}
\begin{figure}[t]
  \centering
  \includegraphics[width=\linewidth]{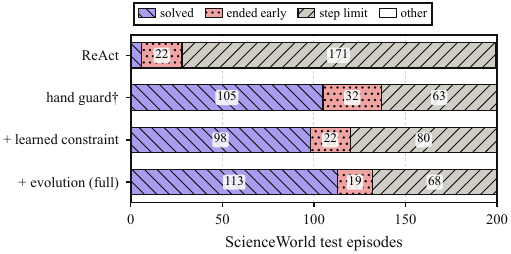}
  \caption{\textbf{Where the 200 \sw{} test episodes end.} Procedures turn step-limit failures into successes; the constraint head removes early failures; evolution removes step-limit failures. ReAct's non-step-limit failures are shown as \emph{other}. \textdagger: an earlier version of the controller (the same configuration with the current code solves 107).}
  \label{fig:failures}
\end{figure}

Figure~\ref{fig:case} follows the credit gate on one failure (\S\ref{sec:credit}), and Figure~\ref{fig:failures} shows how the 200 \sw{} test episodes end (\S\ref{sec:failmodes}). The learned constraint mainly removes early failures (32$\to$22 relative to the hand guard alone).

\section{Unseen Task Types}
\label{app:transfer}
For each \sw{} test task we remove from the retrieval pool all training demonstrations of its task type (\emph{type held out}), or of every type sharing its prefix (\emph{family held out}, \emph{e.g.}, \texttt{test-*}). Everything else is the evolved system with the learned constraint. Table~\ref{tab:transfer} lists success per task type. Paired against the full pool, holding out the type wins 10 and loses 60 tasks, holding out the family wins 7 and loses 85; against ReAct with demonstrations in its prompt they win 56:4 and 31:7. Mean scores (clipped at 0) are 59.8, 25.8 and 10.5. Some \texttt{find-*} and \texttt{chemistry-*} types gain slightly when a sibling type is retrieved instead (\emph{e.g.}, find animal, 1$\to$3).
\begin{table}[h]
\centering
\scriptsize
\setlength{\tabcolsep}{3pt}
\begin{tabular}{lrrrrr}
\toprule
Task type & $n$ & full & type out & family out & ReAct+demo \\
\midrule
conductivity (unknown) & 52 & 42 & 36 & 24 & 2 \\
conductivity & 31 & 20 & 5 & 0 & 0 \\
use thermometer & 25 & 14 & 0 & 0 & 0 \\
melting point (known) & 23 & 5 & 3 & 2 & 1 \\
find non-living thing & 17 & 11 & 4 & 2 & 3 \\
longest-lived & 15 & 11 & 9 & 6 & 3 \\
find living thing & 11 & 4 & 0 & 0 & 0 \\
find plant & 9 & 1 & 0 & 0 & 0 \\
find animal & 7 & 1 & 3 & 0 & 0 \\
melting point (unknown) & 5 & 2 & 0 & 1 & 0 \\
mix secondary color & 4 & 1 & 3 & 0 & 2 \\
\midrule
all (incl.\ $n<4$) & 200 & 113 & 63 & 35 & 11 \\
\bottomrule
\end{tabular}
\caption{\sw{} test success per task type with demonstrations of the type or its family removed from the retrieval pool.}
\label{tab:transfer}
\end{table}

\section{WebShop and ALFWorld: Self-Evolution and Learned Constraints}
\label{app:wsevo}
The \ws{} controller has three editable components: the form of the search query, the order in which result pages are visited, and the rule for committing to a purchase (12 configurations in total). Patches are keyed by product category. On 1{,}500 training goals the controller succeeds on 1{,}085; each of the 415 failures is replayed under the 11 alternative configurations, and only 29 (7\%) can be repaired by any of them. A configuration is accepted for a category only if it breaks none of that category's existing successes, which leaves patches for 7 categories. No LLM is involved.
\begin{center}
\footnotesize
\setlength{\tabcolsep}{3.5pt}
\begin{tabular}{llccc}
\toprule
Split & Library & Succ. & Reward & vs.\ base \\
\midrule
held-out (600) & base & 436 & 0.876 & \\
 & evolved & \textbf{440} & \textbf{0.879} & 5:1 \\
 & random & 397 & 0.830 & 0:39 \\
\midrule
test (200) & base & 139 & 0.854 & \\
 & evolved & \textbf{141} & \textbf{0.860} & 2:0 \\
\bottomrule
\end{tabular}
\end{center}
Random non-default configurations for the same 7 categories, without validation, lose 39 held-out tasks, so the validation step is what makes the edits safe. Test was run once, after the evolved library was better on held-out tasks; only 24 test episodes fall in patched categories. Most remaining \ws{} failures choose the wrong item, which these edits cannot change.

\paragraph{Learned commit rule.} Most \ws{} failures come from buying the wrong item, so we also learn when to buy. Simulated purchases on 2{,}000 further training goals give 40{,}000 visited items with their true rewards (3{,}249 with reward 1). A probe on the hidden state of Qwen2.5-7B (layer 27, selected on held-out items) and a TF-IDF classifier on the same text predict whether buying an item succeeds; at the commit point, the prediction ranks the visited items and decides when to buy. On held-out items the hidden-state probe reaches an AUC of 0.994 (TF-IDF 0.943). On the 600 held-out goals:
\begin{center}
\footnotesize
\setlength{\tabcolsep}{3.5pt}
\begin{tabular}{lccc}
\toprule
Commit rule & Succ. & Reward & vs.\ hand rule \\
\midrule
hand-written & \textbf{436} & \textbf{0.876} & \\
hidden-state probe & 423 & 0.853 & 0:13 \\
\quad + evolved patches & 428 & 0.858 & 5:13 \\
TF-IDF on item text & 396 & 0.821 & 3:43 \\
\bottomrule
\end{tabular}
\end{center}
The hidden-state probe substantially outperforms TF-IDF (33:6 tasks) and closely approaches the hand-written commit rule (428 vs.\ 436 when combined with evolved patches) without domain-specific rules; following our held-out selection protocol, only configurations that improve over the base controller on held-out tasks are evaluated on test.

\paragraph{Learned search order on \alf{}.} The \alf{} controller looks for an object by visiting receptacles in the order of a count prior from training demonstrations (object class to receptacle class). We replace this order with the predicted probability that a receptacle holds the object, trained on searches over separate training games in which every receptacle is opened. On held-out games, the hidden-state probe (layer 20) reaches an AUC of 0.926, against 0.873 for TF-IDF and 0.842 for the count prior, and puts a receptacle holding the object first in 66.1\% of searches (54.5\% and 52.7\%). On 600 held-out training games, the count prior solves 587, the hidden-state probe 578 (11:20) and TF-IDF 569 (12:30). Consistent with \sw{} and \ws{}, reading the policy's hidden state outperforms text-based TF-IDF (17:8 tasks) and closely approaches the hand-designed heuristic upper bound without domain engineering.

\end{document}